\documentclass[letterpaper, 10 pt, conference]{ieeeconf}  % Comment this line out if you need a4paper

\IEEEoverridecommandlockouts                              % This command is only needed if
\usepackage{amsmath,amssymb,amsfonts}
\usepackage{booktabs}
\usepackage{multirow}
\usepackage{siunitx}
\usepackage{cite}
\usepackage{graphicx}
\usepackage{textcomp}
\usepackage{xcolor}
\usepackage{algorithm}
\usepackage{algpseudocode}
\usepackage{listings}
\usepackage{comment}
\usepackage{verbatim}
\usepackage{caption}
\usepackage{subcaption}
\usepackage{tabularx}
\usepackage{hyperref}
\usepackage{float}
\newtheorem{definition}{Definition}
\usepackage[most]{tcolorbox}

\title{\LARGE \bf
 Agentic Iterative Training
of Driving Controllers \\ on Imperfect Behaviors
}

\author{Yuang Geng$^{1}$, Jianan Gu$^{1}$, Zhongzheng Ren Zhang$^{1}$,\\ Kang Gao$^{2}$, Kang Yang$^{1,*}$, Ivan Ruchkin$^{1}$\\ $^{1}$University of Florida \quad $^{2}$Michigan State University\\ $^{*}$Corresponding author}
\begin{document}

\maketitle
\thispagestyle{empty}
\pagestyle{empty}

%%%%%%%%%%%%%%%%%%%%%%%%%%%%%%%%%%%%%%%%%%%%%%%%%%%%%%%%%%%%%%%%%%%%%%%%%%%%%%%%

\begin{abstract}
Imitation Learning for autonomous driving depends critically on the quality of training data, yet human driving data inevitably contains misbehaviors (e.g., unnecessary steering on a straight road). Identifying them through human annotation is labor-intensive, so the challenge is to remove incorrect actions without human filtering while retaining rare but useful behaviors. In our setting, the controller and training data evolve over rounds of training, filtering, and deployment. To address that challenge, we propose an agentic framework that autonomously executes the full loop of curating the imperfect data, training a controller, deploying it, collecting new data, and deciding hyperparameters. One contribution is a two-stage cleaning mechanism: a fully unsupervised vision-action autoencoder scores each image-action pair; the agent adaptively sets thresholds from evolving score distributions and deployment feedback; finally, only a small ``gray zone'' of data is sent to a Vision-Language Model (VLM) to review action appropriateness. Validated on a physical DonkeyCar platform, our proposed pipeline achieves an initial detection AUC of $0.94$ and reduces mean cross-track error (CTE) from $0.13$ to $0.09$\,m over four deployment rounds. The final CTE is up to $10\%$ lower than with fixed filtering rules, and selective VLM review across four rounds uses $92.0\%$ fewer tokens than a single pass of full-dataset VLM cleaning.
\end{abstract}

%%%%%%%%%%%%%%%%%%%%%%%%%%%%%%%%%%%%%%%%%%%%%%%%%%%%%%%%%%%%%%%%%%%%%%%%%%%%%%%%
\section{Introduction}
\label{sec:intro}

Imitation Learning (IL) is widely used for vision-based autonomous driving: a neural controller maps images to actions by imitating human driving~\cite{lemero2022survey,zheng2022imitation,li2024autonomous}.
Controller performance depends on the quality
of the training data~\cite{wu2025learning}. However, human-collected training
data is rarely perfect: it can contain \textit{misbehaviors} (e.g., unnecessary steering on a straight road). The trained controller could reproduce this misbehavior ~\cite{cao2022learning,belkhale2023data}, and thus removing misbehaviors can improve controller performance~\cite{geng2025unsupervised}. Unfortunately,  real-life training data does not come with quality labels that indicate misbehaviors. %which demonstrations should be retained.

\looseness=-1
Driving data is inherently multimodal, and its quality should be judged jointly from the context and action. 
For instance, an image may appear normal while its action is inconsistent with the scene; conversely, an unusual image-action pair avoiding a collision is valuable.
In the absence of quality labels, unsupervised detectors score each image-action pair by its deviation from the training distribution~\cite{geng2025unsupervised}. Such scores can be a useful statistical signal, but they capture \textit{distributional rarity} rather than \textit{task performance}. Therefore, they cannot alone distinguish genuine misbehaviors from rare but useful actions.

% Our goal is broader than one-shot training data cleaning: 
Thus, there is a need for an \textit{autonomous capability for iterative training} --- to improve an imitation-learning controller by repeatedly curating with an imperfect training set and collecting data in the physical world. In each round, one must curate the available data, train and deploy
a controller, incorporate newly collected data and driving feedback, and decide whether another round is worthwhile. 

The setting of autonomous iterative training curation raises two research challenges. %First, the agent must close the iterative training loop autonomously.  
First, one must adapt  data curation and collection based on history: distributions and controller behaviors change across iterations, so hardcoded procedures may not stay suitable. % that is suitable in one round may be unsuitable in the next. 
%The agent must adapt its cleaning decisions from evolving data statistics and cleaning history.
% , while terminating when further iterations are unlikely to
% justify their physical and computational cost. 
Second, one must learn from imperfect behaviors without quality labels. Aggressive removal of anomalies can discard rare but useful actions, such as sharp steering near an obstacle, whereas conservative removal can retain too many misbehaviors. Instead, one could use data statistics and task context to infer which data is high quality without direct supervision on its quality.

We propose an \textbf{agentic training pipeline} that addresses these two challenges within a single curation-training-deployment loop. The agent observes anomaly-score statistics and curation history, calls data-curation and controller-training tools, and uses deployment feedback to plan the next round. 
For filtering imperfect behavior data, we design a two-stage mechanism: it first applies fully unsupervised vision-action anomaly detection and then uses a Vision-Language Model (VLM) to review candidate removals. For autonomous iteration, the agent uses numerical tools, updated score distributions, and previous driving outcomes to select an anomaly threshold and decide when to stop. Notably, the entire loop is fully autonomous: it requires no human effort at any stage (e.g., no labeling behaviors as useful/incorrect). %sample-level quality labels.
% pretrained VLM knowledge and measured deployment feedback provide complementary semantic and physical evidence.

We evaluate the agentic framework on a physical DonkeyCar racing platform~\cite{donkeycar,li2024autonomous}, using cross-track error (CTE) to
measure controller performance. We compare our outcomes against prior fixed-threshold
cleaning, a rule-based variant without a large language model (LLM) decision, an
unsupervised video anomaly detector, and an oracle controller trained on clean training data. We also evaluate rare-but-useful pair retention and computational cost. These comparisons assess whether the cleaning decisions preserve useful training data and improve the controller within the available budget.
Over four rounds, our framework reduces mean CTE from $0.126$ to
$0.089$\,m. Among the pairs retained through
VLM review, $88.0$--$92.9\%$ are correct actions according to evaluation labels.
Our contributions are as follows:
\begin{itemize}
    \item An agentic framework that closes the data-curation,
    controller-training, deployment, and data-collection loop for physical
    autonomous driving.

    \item A two-stage cleaning mechanism that combines fully unsupervised vision-action anomaly detection with prompted VLM review to retain rare-but-useful actions.

    \item An adaptive decision mechanism that iteratively selects cleaning thresholds based on evolving score distributions and
    deployment history.

    \item A physical DonkeyCar evaluation covering driving performance,
    rare-behavior retention, adaptive decisions, and computational cost.
\end{itemize}

The rest of the paper is organized as follows. Section~\ref{sec:related} reviews
related work; Section~\ref{sec:problem} formalizes label-free iterative cleaning
and its two subproblems; Section~\ref{sec:method} presents the agent framework;
Section~\ref{sec:setup} describes the experimental setup; and
Section~\ref{sec:results} reports and discusses the results.

%%%%%%%%%%%%%%%%%%%%%%%%%%%%%%%%%%%%%%%%%%%%%%%%%%%%%%%%%%%%%%%%%%%%%%%%%%%%%%%%
\section{Related Work}
\label{sec:related}

\subsection{Imitation Learning and Data Quality}
Imitation learning is popular for autonomous
driving~\cite{lemero2022survey,zheng2022imitation}, and we focus on behavioral
cloning, which learns expert actions from
observations~\cite{torabi2018behavioral,florence2022implicit}. For instance,
state-of-the-art production systems (e.g.\ Tesla FSD) are cloned from fleet
driving data and only afterward refined with reinforcement
learning~\cite{nebot2026eraendtoendautonomytransitioning}. Behavioral cloning inherits whatever is in the human
data, so its performance depends on demonstration quality. Belkhale et al.~\cite{belkhale2023data} define data quality through the divergence of a demonstrated action from the optimal one. Other methods for imperfect demonstrations~\cite{cao2022learning} or self-improvement from mixed-quality data~\cite{bloesch2025vfo} down-weight or filter low-quality training data given a confidence signal. We borrow the
divergence-based notion of quality but with a more challenging assumption: clean the training data with no normal/abnormal labels.

\subsection{Unsupervised and Multimodal Anomaly Detection}
With no labels, low-quality data detection must be fully unsupervised learning, and an unsupervised detector keys on \emph{rarity}: it flags inputs that are statistically atypical relative to the learned normal distribution, not wrong inputs. Reconstruction-based detectors do this by flagging inputs an autoencoder reproduces
poorly~\cite{memorizing-ae,kang-AE,yang2025improved}, and video anomaly detection extends the idea to temporal data~\cite{nayak2021comprehensive,liu2024generalized,2024VideoAD}, with generative cooperative learning (GCL)~\cite{zaheer2022generative} as a representative state-of-the-art baseline. These detectors are single-modality, scoring image frames or video alone. To our knowledge, unsupervised detection for multimodal vision--action demonstrations remains scarce. Only a few instances are the reconstruction-based vision-action cleaners~\cite{geng2025unsupervised}. We build on that line of work by using
 a dual vision-action autoencoder and Pearson correlation
coefficient (PCC)~\cite{rahadian2023image}
for unsupervised cleaning. We extend this detector with an adaptive threshold and VLM verification of the detected image-action pairs.

\subsection{LLM/VLM Agents for Data Curation}
An agent is a large language or vision-language model that perceives a task,
plans over it, calls tools, and acts with little human input. Such agents are
now widely used across science and engineering and are increasingly
capable~\cite{wang2024survey}, including for reasoning about driving
scenes~\cite{wen2023road,tian2024drivevlm,sima2024drivelm}.
Closest to our setting, LLM/VLM agents have been used to filter, label, and
curate training data~\cite{bendinelli2025exploring,zhou2025survey}, typically by
querying the model on every sample. We use an agent far more sparingly: it sets
two thresholds per round from a rendered distribution plot, and the VLM
only reviews selected pairs between the thresholds. In contrast, curation that
scores every sample with a VLM incurs higher computational cost, as our results show.

%%%%%%%%%%%%%%%%%%%%%%%%%%%%%%%%%%%%%%%%%%%%%%%%%%%%%%%%%%%%%%%%%%%%%%%%%%%%%%%%
\section{Problem Setup}
\label{sec:problem}

\subsection{Label-Free Data Curation for Imitation Learning}
\label{sec:setup-notation}
Given a dataset $\mathcal{D}^k=\{(x_i,a_i)\}_{i=1}^{N_k}$ of images and
recorded actions without human quality labels, we filter it to
$\widehat{\mathcal{D}}^k_{\text{normal}}$, train a controller $\pi^k$,
and deploy it to collect new pairs $\mathcal{D}^k_{\text{new}}$.
The cleaned and newly collected data form the next round:
\begin{equation}
\resizebox{0.92\columnwidth}{!}{$
\mathcal{D}^k
\xrightarrow[f^k,\ \tau^k]{\text{detect + reclaim}}
\widehat{\mathcal{D}}^k_{\text{normal}}
\xrightarrow{\text{train}}
\pi^k
\xrightarrow{\text{deploy + collect}}
\mathcal{D}^{k+1}=\widehat{\mathcal{D}}^k_{\text{normal}}\cup\mathcal{D}^k_{\text{new}}
$}
\label{eq:loop}
\end{equation}

We seek to design an agent $\mathcal{G}$ automating this loop by reading data statistics and previous
driving feedback, calling cleaning and training tools. Our overall problem is to obtain a high-performing controller $\pi^{k}$ in terms of performance cost $J$ (e.g., cross-track error (CTE)). This process needs to be performed without human annotations and while limiting the time spent on cleaning, training, and deployment:
\begin{equation}
\min_{\mathcal{G}}\ \mathbb{E}[J(\pi^{k})]
\quad\text{s.t.}\quad \mathbb{E}[T(\mathcal{G})]\le B_T,
\label{eq:overall-objective}
\end{equation}
where $T$ is the total elapsed time under budget $B_T$.
This requires solving two subproblems: retaining useful but rare data that
unsupervised cleaning would otherwise delete, and adapting cleaning decisions across rounds.

\begin{figure*}[th]
\centering
\includegraphics[width=\textwidth, trim=0pt 150pt 0pt 0pt,
  clip]{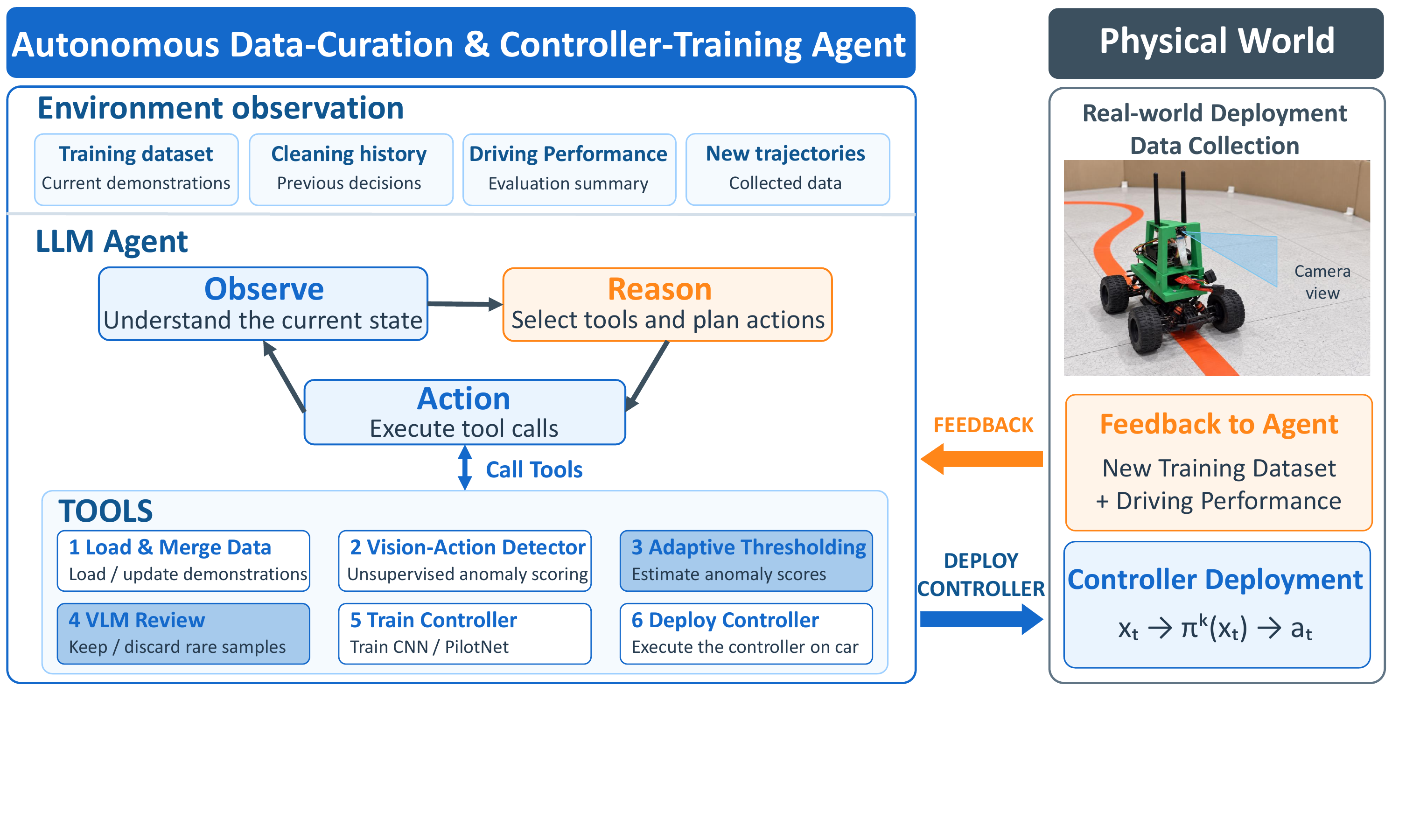}
\caption{Overall agentic pipeline. The agent observes the current data and
deployment outcomes, selects tools for data filtering and controller training,
and closes the loop through physical-world feedback.}
\label{fig:pipeline}
\end{figure*}

\subsection{Subproblem 1: Retaining Rare-but-Useful Data}
\label{sec:challenge1}

Real-world datasets do not include sample-level
quality labels. Unsupervised cleaning usually relies on statistical cues, but rarity does not imply incorrectness: it may remove a rare yet useful action together with authentic misbehavior.
Let $\Pi_{\mathrm{acc}}$ contain policies that satisfy the task, such as a performance tolerance $e_{\max}$. For action-space tolerance $\epsilon_a$, define a data usefulness predicate $g$:
\begin{equation}
g(x,a)=\mathbf{1}\!\left[
\exists\pi\in\Pi_{\mathrm{acc}}:
\lVert a-\pi(x)\rVert\le\epsilon_a
\right],
\label{eq:goodness}
\end{equation}
where $g$ is not available during cleaning. 

A rare-but-useful image-action pair has low probability density and satisfies $g(x,a)=1$. 
An unsupervised detector may assign
such a pair a score similar to that of an incorrect action, causing it to be removed. At iteration $k$, we define these useful pairs at risk of erroneous removal as

% Since such a pair can receive the same low PCC score from existing methods (like a genuine mistaken control action), unsupervised cleaning may incorrectly remove it. We define these pairs as
\begin{equation}
\mathcal{V}^{k}_{\star}
=
\bigl\{(x_i,a_i)\in\mathcal{D}^k:
\underbrace{s_i<\tau^k}_{\text{flagged as anomalous}}
\ \wedge\
\underbrace{g(x_i,a_i)=1}_{\text{actually acceptable}}
\bigr\},
\label{eq:rare-good}
\end{equation}
where $s_i$ is the anomaly score, with lower values indicating stronger anomaly evidence, and $\tau^k$ is the filtering threshold. The
challenge is to retain these useful pairs through a limited budget while removing genuine errors.

\subsection{Subproblem 2: Adaptive Cleaning Decisions}
\label{sec:challenge2}

\looseness=-1
Each cleaning round changes the dataset and its anomaly score distribution, so the same cleaning parameters may become too aggressive or conservative.
Let $D_k$ be the current score distribution, and let $H_{k-1}$ be the history of past cleaning decisions and deployment outcomes. The agent adapts
the cleaning parameters $\theta_k$ such as filtering thresholds for discarding samples:
\begin{equation}
\theta_k
=
\mathcal{G}_{\mathrm{decide}}(D_k,H_{k-1})
\label{eq:threshold-fn}
\end{equation}

\section{Agentic Data Cleaning Framework}
\label{sec:method}
Our framework uses an observe-reason-act agent to coordinate data filtering,
controller training, physical deployment, and data collection. As shown in
Fig.~\ref{fig:pipeline}, deployment outcomes return to the agent as observations,
forming a closed loop that improves both the training data and the controller.

\subsection{Agent Interaction and Tool Use}
\label{sec:method-agent}
At each round, the agent observes anomaly scores, their distribution
statistics, and the outcomes of previous filtering and deployment. For example,
it can observe the distribution of per-sample anomaly scores and per-trajectory driving metrics such as mean cross-track error and completion rate. It then selects a tool operation, records a short decision rationale,
and receives the tool output as part of its next observation.
These interactions form a \textit{cleaning trajectory} $\zeta$:
\begin{equation}
\zeta=\langle(o_t,d_t,u_t)\rangle_{t=0}^{L},
\label{eq:cleaning-trajectory}
\end{equation}
where $o_t$ is the observation, $d_t$ the recorded decision rationale, and
$u_t$ is the tool operation (i.e., the selected tool together with its arguments).
The value returned by a tool enters the trajectory as part of the next observation $o_{t+1}$. 
The trajectory carries information across rounds; one round can contain several tool calls. The rationale documents a
decision rather than certifying its correctness.

The available tools compute anomaly scores, calculate candidate thresholds,
query the VLM, train and deploy the controller, and terminate the loop. For
example, the agent may run the K-means tool to separate bimodal scores, or call the VLM to review a flagged image-action pair. Only the VLM has access to raw image-action pairs --- the agent never inspects individual samples. Its decisions rely on the interaction history, tool outputs, and dataset-level summaries (e.g., anomaly score statistics).

\subsection{Two-Stage Data Cleaning}
\label{sec:method-tools}
\label{sec:method-goodness}
\begin{figure}[t]
\centering
\includegraphics[
  page=1,
  width=\columnwidth
]{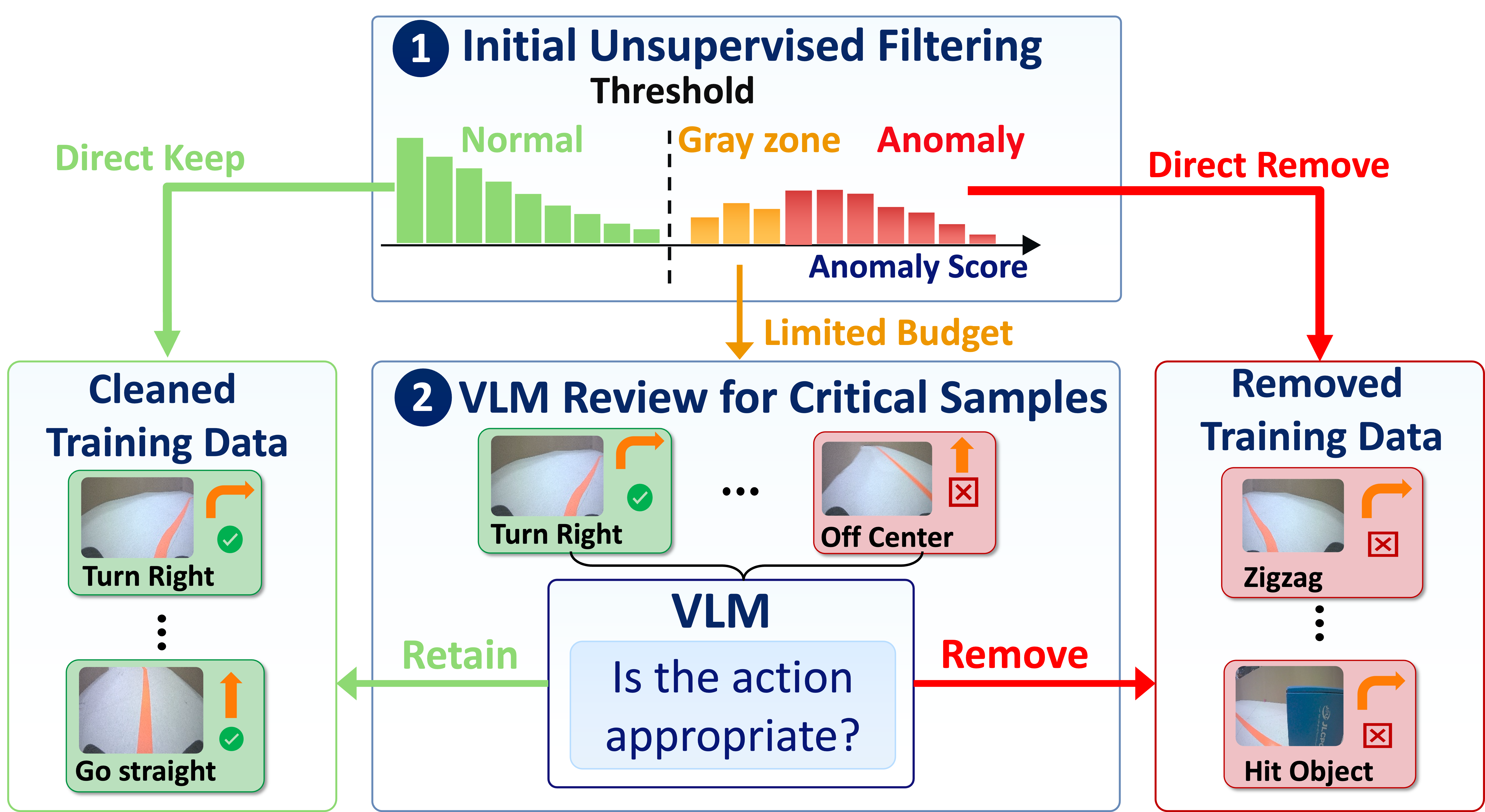}
\caption{Two-stage cleaning with fully unsupervised anomaly filtering and
budgeted VLM review of flagged samples.}
\label{fig:two-stage-cleaning}
\end{figure}

Our approach separates statistical anomaly detection from semantic judgment.
Stage~1 flags unusual image-action pairs without quality labels, while
Stage~2 asks a VLM whether selected flagged actions are acceptable for their
images. This design retains rare but useful demonstrations without applying
the VLM to the full dataset (See Fig.~\ref{fig:two-stage-cleaning}).

\noindent\textbf{Stage 1: fully unsupervised anomaly detection.}
We build each cleaning round on an unsupervised multimodal autoencoder detector that scores image-action pairs without human annotations or quality labels~\cite{geng2025unsupervised}. Two encoders, image (CNN) and action (MLP), map the inputs into a shared latent space, whose averaged code a decoder reconstructs back to the image. Hence, a pair is reconstructed well only when its action matches the scene. The detector is trained with reference loss~\cite{geng2025unsupervised}:
\begin{equation}
\mathcal{L} = \mathcal{L}_{\text{rec}} + \lambda\,\mathcal{L}_{\text{refer}},
\label{eq:loss}
\end{equation}
where $\mathcal{L}_{\text{rec}}$ is the pixel-wise reconstruction error and $\mathcal{L}_{\text{refer}}$ is a latent reference loss that pulls each pair toward a set of sampled reference latents; normal pairs then reconstruct well while misbehaviors do not, as they are dragged toward the nearest normal reference.

\looseness=-1
Let $s_i^k$ denote the Pearson Correlation Coefficient (PCC) score of frame $i$ at iteration $k$. Each reconstruction $\hat{x}_i$ is quantified using the PCC with original image $x_i$:
\begin{equation}\label{eq:pcc}
  s_i^k = \frac{(\hat{x}_i-\overline{\hat{x}}_i)^\top(x_i-\bar{x}_i)}
  {\lVert\hat{x}_i-\overline{\hat{x}}_i\rVert_2\,
   \lVert x_i-\bar{x}_i\rVert_2}.
\end{equation}

This PCC score lies in $[-1,1]$, with lower values indicating worse reconstruction and therefore stronger anomaly evidence.
Using the thresholds
$\tau_{\text{low}}^k<\tau_{\text{high}}^k$ from
Section~\ref{sec:adaptive_threshold}, we remove pairs below
$\tau_{\text{low}}^k$, retain pairs at or above $\tau_{\text{high}}^k$,
and send pairs between the thresholds for VLM review.

\begin{equation}
\begin{cases}
\text{Remove}, & s_i^k < \tau_{\text{low}}^k,\\
\text{VLM review}, &
\tau_{\text{low}}^k \leq s_i^k < \tau_{\text{high}}^k,\\
\text{Retain}, & s_i^k \geq \tau_{\text{high}}^k.
\end{cases}
\end{equation}

\smallskip
\noindent\textbf{Stage 2: VLM review of flagged samples.}
The autoencoder usually captures what is typical in the collected data, but typical is not the same as correct. For instance, a sharp avoidance maneuver may be atypical yet appropriate for its scene. This distinction can be made with a VLM, but such review is computationally expensive, so we do not apply it to every single image-action pair.
Instead, we send the detector's borderline-flagged anomalies to the VLM, which judges each pair against its scene rather than against the data distribution. As a result, we keep behaviors that unsupervised filtering alone would discard.

The \textit{``gray region''} $G_k$ for VLM review is defined as
\begin{equation}
G_k=\{(x_i,a_i)\in\mathcal{D}^k:
\tau_{\text{low}}^k\le s_i^k<\tau_{\text{high}}^k\}.
\label{eq:gray-zone}
\end{equation}

To limit computational costs, we review a random subset $R_k\subseteq G_k$ of at most 300 pairs; if
$|G_k|\leq300$, then $R_k=G_k$. Only reviewed pairs receiving
a \texttt{keep} judgment are retained from the gray region.
For each pair, VLM receives a single image, the numerical control
action, and the task prompt that describes acceptable driving. It returns a \texttt{keep}/\texttt{discard}
judgment and a short explanation. An uncertain
or invalid response is treated as \texttt{discard}.

Let $\mathcal{K}_k=\{(x_i,a_i)\in R_k:
\mathcal{O}_{\mathrm{VLM}}(x_i,a_i)=\texttt{keep}\}$ denote the
pairs retained by the VLM. The final training set is
\begin{equation}
\widehat{\mathcal{D}}^k_{\mathrm{normal}}
=\{(x_i,a_i)\in\mathcal{D}^k:s_i^k\ge\tau_{\text{high}}^k\}
\cup\mathcal{K}_k.
\label{eq:retain}
\end{equation}

Thus, pairs at or above the upper threshold are retained directly,
while gray-zone pairs are retained only with a VLM \texttt{keep}
judgment. Pairs below the lower threshold and gray-zone pairs with
\texttt{discard}, uncertain, or invalid responses are removed.
Note that the VLM judgment is an estimate of acceptability, not a
ground-truth quality label.

% Let $\mathcal{K}_k$ be the subset of VLM-reviewed pairs $ G_k$ that the VLM decides to keep:
% $\mathcal{K}_k=\{(x_i,a_i)\in G_k:
% \mathcal{O}_{\mathrm{VLM}}(x_i,a_i)=\texttt{keep}\}$.
% The final training set is
% \begin{equation}
% \widehat{\mathcal{D}}^k_{\mathrm{normal}}
% =(\mathcal{D}^k\setminus\mathcal{C}_k)\cup\mathcal{K}_k.
% \label{eq:retain}
% \end{equation}
% Thus, unsupervised filtering removes statistically anomalous pairs, while
% semantic review retains flagged pairs whose actions are appropriate for the
% observed scene. The frozen VLM supplies an estimate of acceptability, not a
% ground-truth quality label.

\smallskip

\subsection{Adaptive Threshold Selection}
\label{sec:adaptive_threshold}

We use two thresholds to route frames for automatic removal, VLM verification, or retention, where lower scores indicate rarer and potentially abnormal image-action pairs.

\noindent\textbf{Screening threshold $\tau_{\text{high}}^k$.}
Per iteration $k$, we compute the bimodality coefficient
\begin{equation}
b^k =
\frac{(\gamma^k)^2+1}
{\kappa^k+\frac{3(N_k-1)^2}{(N_k-2)(N_k-3)}},
\end{equation}
where $N_k>3$ is the number of frames, and $\gamma^k$ and $\kappa^k$ are the bias-corrected sample skewness and excess kurtosis~\cite{BC_hyperparameter}.
% Cite Pfister et al. (2013).
Using $5/9$ as a well-performing heuristic benchmark from existing work~\cite{BC_hyperparameter}, we set

\begin{equation}
\tau_{\text{high}}^k =
\begin{cases}
(c_1^k+c_2^k)/2, & b^k>5/9,\\
\mu^k-\alpha^k\sigma^k, & b^k\leq5/9,
\end{cases}
\end{equation}
% \begin{equation}
% \tau_{\text{screen}}^k =
% \begin{cases}
% (c_1}^k+c_{\text{high}}^k)/2, & b^k>5/9,\\
% \mu^k-\alpha^k\sigma^k, & b^k\leq5/9,
% \end{cases}
% \end{equation}
where $c_1^k$ and $c_2^k$ are the centers from two-cluster K-means, and $\mu^k$ and $\sigma^k$ are the PCC mean and standard deviation. The coefficient $\alpha^k>0$ specifies how many standard deviations below the mean the threshold is placed.
The agent selects $\alpha$ from the PCC distribution and available cleaning history.

% \noindent\textbf{Bottom threshold for gray zone.}
% The agent selects $\tau_{\text{low}}^k$ to identify high-confidence anomalies using the PCC distribution plot, historical cleaning records, and controller performance feedback. In the first iteration, it uses only the current PCC distribution. Each frame is processed as:

\noindent\textbf{Lower bound of gray zone $\tau_{\text{low}}^k$.}
The agent selects $\tau_{\text{low}}^k<\tau_{\text{high}}^k$
to balance automatic removal against opportunities for semantic recovery. Raising this threshold removes more pairs without review, whereas lowering it makes more low-scoring pairs eligible for VLM review.
The agent uses the current PCC histogram and, when available, previous cleaning outcomes and deployment CTE to make this decision.
This threshold is a heuristic boundary for automatic removal based on agent, not a guarantee that the excluded pairs are incorrect.

\subsection{Iterative Cleaning and Controller Improvement}
\label{sec:method-loop}
In each round, the agent trains the anomaly scorer, selects a threshold, filters the data, reviews selected flagged pairs, and trains a vision-based controller on the retained data. VLM-retained pairs receive a higher training weight $w_{\mathrm{rare}} = 2$ than other retained pairs, whose weight is 1.
Deployment returns CTE and new pairs, which are combined with the cleaned
set as in Eq.~\eqref{eq:loop}. The history records tool outcomes, parameter
choices, VLM decisions, and elapsed time. Each controller is assessed under
the same evaluation protocol in Section~\ref{sec:perf_metric}. The framework keeps the historical
checkpoint of controller weights with the lowest measured CTE and returns it when the loop terminates.
% , even if a later round deteriorates.

\begin{algorithm}[t]
\caption{Agent-coordinated iterative training}
\label{alg:loop}
\begin{algorithmic}[1]
\Require $\mathcal{D}^0$; maximum rounds $K$; time budget $B_T$
\Ensure lowest-CTE controller, if available
\State Initialize empty history $H$ and checkpoint record
\For{$k=0$ \textbf{to} $K-1$}
  \If{Insufficient budget for another round}
    \State \textbf{break}
  \EndIf
  \State Train autoencoder; compute PCC scores $\{s_i^k\}$
  \State Compute $b^k$, $\mu^k$, $\sigma^k$; plot PCC distribution
  \If{$b^k>5/9$}
    \State Run two-cluster K-means to obtain $c_1^k,c_2^k$
    \State $\tau_{\text{high}}^k\gets(c_1^k+c_2^k)/2$
  \Else
    \State Agent picks $\alpha^k$ from PCC distribution and $H$
    \State $\tau_{\text{high}}^k\gets\mu^k-\alpha^k\sigma^k$
  \EndIf
  \State Agent picks $\tau_{\text{low}}^k$
  from PCC distribution and $H$
  \State $G_k \gets
\{(x_i,a_i) \in \mathcal{D}^k :
\tau_{\mathrm{low}}^k \leq s_i^k < \tau_{\mathrm{high}}^k\}$
  \State Sample $R_k\subseteq G_k$ with $|R_k|=\min(300,|G_k|)$
  \State VLM reviews each image-action pair in $R_k$
  \State $\mathcal{K}_k\gets\{(x_i,a_i)\in R_k:
  \mathcal{O}_{\mathrm{VLM}}(x_i,a_i)=\texttt{keep}\}$
  \State Retain high-score pairs and $\mathcal{K}_k$
  per Eq.~\eqref{eq:retain}
  \State Train $\pi^k$ on retained data $\widehat{\mathcal{D}}^k_{\mathrm{normal}}$ with weight
  $w_{\mathrm{rare}}$ for $\mathcal{K}_k$
  \State Deploy $\pi^k$; collect CTE and $\mathcal{D}^k_{\mathrm{new}}$
  \State Update lowest-CTE checkpoint if needed
  \State Append thresholds, VLM decisions, CTE, and resource usage to history $H$
  \If{Agent recommends stopping or resource limit reached}
    \State \textbf{break}
  \EndIf
  \State Update $\mathcal{D}^{k+1}$ using Eq.~\eqref{eq:loop}
\EndFor
\State \Return Lowest-CTE historical checkpoint
\end{algorithmic}
\end{algorithm}

% \begin{algorithm}[t]
% \caption{Agent-coordinated iterative cleaning}
% \label{alg:loop}
% \begin{algorithmic}[1]
% \Require $\mathcal{D}^0$; maximum rounds $K$; time budget $B_T$;
% per-review query cap $B_{\max}=300$
% \Ensure trained controller, or no controller if training never completes
% \State initialize history $H$, elapsed-time record, and best-checkpoint record
% \For{$k=0$ \textbf{to} $K-1$}
%   \If{insufficient remaining budget for another round}
%     \State \textbf{break}
%   \EndIf
%   \State train autoencoder; compute raw PCC scores on $\mathcal{D}^k$
%   \State observe histogram, statistics, and history $H$
%   \State select $\tau^k$ using Section~\ref{sec:method-adaptive}
%   \State form flagged set $\mathcal{C}_k$ and review subset $G_k$
%   \State query VLM on $G_k$; construct $\mathcal{K}_k$
%   \State construct retained data using Eq.~\eqref{eq:retain}
%   \State train $\pi^k$; deploy to collect CTE and $\mathcal{D}^k_{\mathrm{new}}$
%   \State evaluate under the common protocol; update lowest-CTE checkpoint
%   \State append decisions, tool outcomes, and resource usage to $H$
%   \If{agent recommends stopping or a resource limit is reached}
%     \State \textbf{break}
%   \EndIf
%   \State update $\mathcal{D}^{k+1}$ using Eq.~\eqref{eq:loop}
% \EndFor
% \State \Return lowest-CTE historical checkpoint, if available
% \end{algorithmic}
% \end{algorithm}

%%%%%%%%%%%%%%%%%%%%%%%%%%%%%%%%%%%%%%%%%%%%%%%%%%%%%%%%%%%%%%%%%%%%%%%%%%%%%%%%
\section{Experimental Setup}
\label{sec:setup}
We experiment with the realistic DonkeyCar autonomous racing platform~\cite{li2024autonomous}, a widely-used testbed that replicates real-world racing challenges in a controlled lab environment.
This section describes our hardware platform, dataset collection, implementation details, and evaluation methodology.

\looseness=-1
Our experimental vehicle employs a Jetson Orin NX\textcopyright~as the onboard computer, which can process up to 100~TOPS and run CNN pixel-to-action controllers. The vehicle is equipped with a front-facing RGB camera whose resolution was set to $224\times224$, and each action $\mathbf{a}_i$ is the continuous steering command in $[-1,1]$.

\subsection{Data Collection} 
All data are collected with a DonkeyCar driving on a closed-loop track. The track is marked with an orange guideline and enclosed by walls, with two obstacles (e.g., plastic boxes) placed along the driving route. Our dataset contains three categories of low-quality data (misbehaviors).

\begin{enumerate}
    \item \textbf{Hit Wall:} The driver accidentally steers the car into the track walls and backs up.
    \item \textbf{Hit Obstacle:} The driver accidentally steers the vehicle into an obstacle on the track.
    \item \textbf{Zigzag Drive:} The human driver deliberately steers the car in a zigzagging pattern across multiple laps.
\end{enumerate}

% \noindent\textit{A. Hit Wall:} The driver accidentally steers the car into the track walls and back up.
% \noindent\textit{B. Hit Obstacle:} The driver deliberately steers the vehicle into an obstacle on the track.
% \noindent\textit{C. Zigzag:} The human driver deliberately steers the car in a zigzagging pattern across multiple laps. Since the car still navigates the track, this category may contain some normal driving behaviors mixed with systematic deviations, making it a more challenging anomaly type for detection.

\begin{figure}[ht]
    \centering
    \label{fig:example-misbehavior}
    \begin{subfigure}{\linewidth}
        \includegraphics{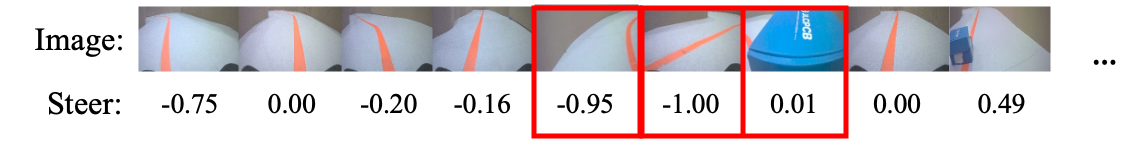}
        \vspace{-6mm}
        \caption{Original IL training data with anomalies; Red frames indicate inappropriate pairs (negative: turn left; positive: turn right). 
        \vspace{2mm}
        }
        \label{fig:dataset_samples}
    \end{subfigure}
    \begin{subfigure}{\linewidth}
        \includegraphics{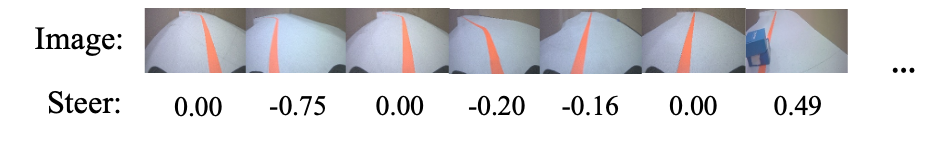}
        \vspace{-2mm}
        \caption{Cleaned IL training data after misbehavior detection.}
        \label{fig:cleaned_samples}
    \end{subfigure}
    
    \caption{Examples of vision-action data for imitation learning.}
    \label{fig:dataset_comparison}
\end{figure}

For the initial dataset $\mathcal{D}^0$, we collected 12,000 normal vision-action pairs, 500 zigzag actions, 500 hit-wall actions, and 500 hit-obstacle actions. Each iteration adds 1000 newly collected image-action pairs to the retained training data.
Ground-truth labels of normal and misbehavior pairs are only for evaluation purposes and are never used in the training loop. Examples of normal and abnormal vision-action pairs are demonstrated in Fig.~\ref{fig:dataset_samples} and~\ref{fig:cleaned_samples}.

\subsection{Neural Networks Implementation}

The controller uses PilotNet, a CNN that
maps front-camera images to steering commands~\cite{pilotnet}.
The dual-encoder autoencoder uses a CNN image encoder and an MLP action encoder~\cite{geng2025unsupervised}.
The autoencoder is trained using the Adam optimizer for 100 epochs with a learning rate of $5\times10^{-4}$ and $\lambda=1$. The controller is also trained using the Adam optimizer for 100 epochs, with a learning rate of $1\times10^{-4}$.

\subsection{Vision Language Model (VLM) and Agent}

We use the Qwen3.8-27B checkpoint with the inference framework's default settings
(\texttt{Qwen/Qwen3.8-27B}) as the VLM in our framework~\cite{qwen38}. We deploy the model on a single NVIDIA H200 GPU. The prompt used for the VLM is provided in the video.
For the decision-making agent, we use GPT-5.5 as the underlying language model and access it through the OpenAI API. The prompt used for the agent is provided in the video.

\subsection{Performance Metric}\label{sec:perf_metric}
\begin{figure}[htbp]
    \centering
    \includegraphics[width=0.7\linewidth]{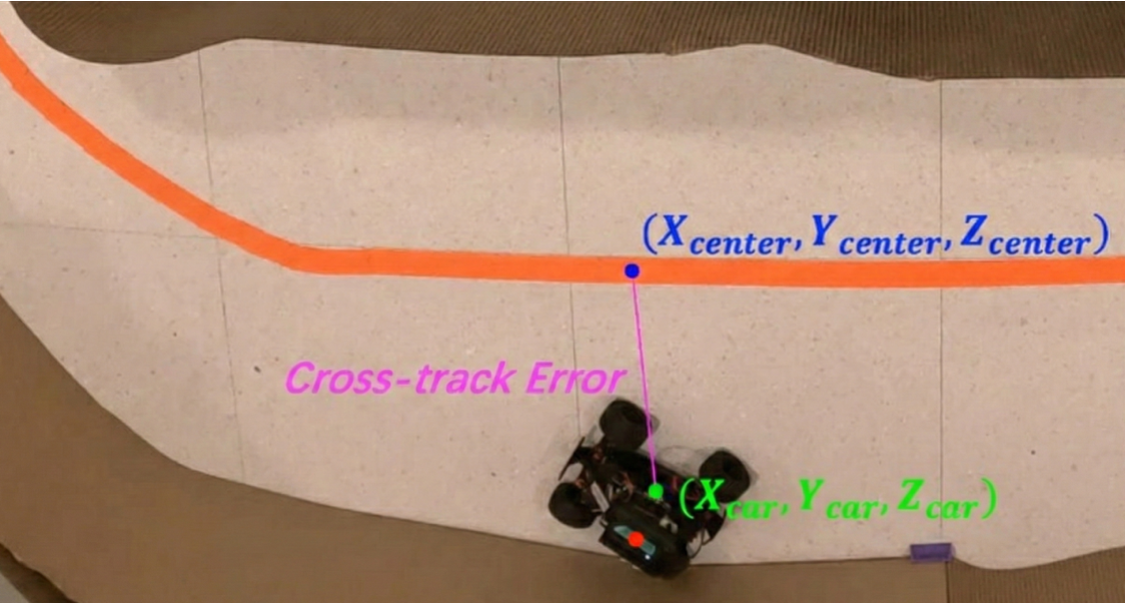} 
    \caption{Demonstration of cross-track error calculation.}
    \label{fig:CTE}
\end{figure}

CTE is our self-driving performance metric. It measures the distance between the car and the track centerline. We mounted an overhead depth camera (Zed Camera\textcopyright) with 2K resolution above the track to capture a top-down view of the entire track. The controller drives the car autonomously for multiple laps while the overhead camera records its trajectory. A green marker affixed to the top of the car is used for estimating the precise position. For each frame, we calculate the CTE: We project the detected green marker onto the ground plane to estimate the car's world position and compute CTE as its Euclidean
distance to the nearest centerline (Fig.~\ref{fig:CTE}). We report the mean and standard deviation of these per-frame distances across deployed laps.
% \begin{itemize}
%     \item Detect the green marker position in the image and transform its 
%     3D coordinates to the ground plane to obtain the car's world position 
%     $(X_{\text{car}}, Y_{\text{car}}, Z_{\text{car}})$.
%     \item Locate the nearest centerline waypoint 
%     $(X_{\text{center}}, Y_{\text{center}}, Z_{\text{center}})$ to the car's 
%     ground position.
%     \item Compute the CTE as the Euclidean distance between the car position 
%     and the nearest centerline waypoint, as illustrated in Fig.~\ref{fig:CTE}.
% \end{itemize}

\subsection{Ablations and Baselines}
We conduct two ablation studies to evaluate the effects of threshold selection and VLM involvement.

\noindent\textit{Threshold Selection.}
We compare the following anomaly filtering strategies:

\begin{itemize}
\item\textit{$\mu-\sigma$}: the fixed threshold rule $\tau=\mu_r-\sigma_r$ for all rounds;

\item\textit{K-means}: a rule-based gap detector that applies K-means threshold candidates;

\item\textit{Oracle}: a quality label-based threshold that removes all anomalous samples.
\end{itemize}

% For all of the above, the resulting gray zone is processed using the same VLM-based recovery procedure. Therefore, differences in performance can be attributed solely to the method.

\noindent\textit{VLM Involvement.}
Consider 3 levels of VLM involvement:

\begin{itemize}

\item\textit{No-VLM}: all samples in the gray zone are discarded without VLM evaluation;

\item\textit{VLM-in-loop}: our proposed method, in which only samples in the gray zone are evaluated by the VLM. The maximum number/budget for VLM review is 300 image-action pairs;

\item\textit{Full-VLM}: every pair in initial training dataset $\mathcal{D}^0$ is evaluated by the VLM.
 
\end{itemize}

\looseness=-1
We compare our anomaly filtering method with six detection baselines: Vanilla CAE, GCL~\cite{zaheer2022generative}, TMAE~\cite{hu2022detecting}, DAST-Net~\cite{kommanduri2024dast}, ROADMAP~\cite{wang2021robust}, and GAN-based anomaly detection~\cite{ravanbakhsh2017abnormal}. 
All methods use the same driving dataset. Since the original methods target video anomaly detection, their models are adapted to our driving data using fixed-length temporal windows. Vanilla CAE, GCL~\cite{zaheer2022generative}, and TMAE~\cite{hu2022detecting} are trained on the complete mixed unlabeled data. DAST-Net~\cite{kommanduri2024dast}, ROADMAP~\cite{wang2021robust}, and GAN~\cite{ravanbakhsh2017abnormal} follow the normal-only/One Class Classification (OCC) protocol and are trained using the manually filtered normal data. We use a post-hoc evaluation protocol, in which ground-truth anomaly labels are used to compute evaluation metrics, including AUC, precision, and recall.

%%%%%%%%%%%%%%%%%%%%%%%%%%%%%%%%%%%%%%%%%%%%%%%%%%%%%%%%%%%%%%%%%%%%%%%%%%%%%%%%
\section{Results and Discussion}
\label{sec:results}

In this section, we first compare anomaly detection performance against other fully unsupervised and semi-supervised (normal-only) baselines. 
Next, we assess the effect of VLM review on controller performance.
We then evaluate adaptive threshold selection across cleaning rounds, examining controller performance and changes in PCCs.
Finally, we compare its computational cost with full-dataset VLM review.

\begin{table}[t]
\centering
\caption{Initial data cleaning comparison of fully and semi-supervised methods.}
\label{tab:method_comparison}
\resizebox{\columnwidth}{!}{%
\begin{tabular}{clccc}
\toprule
\textbf{Category} & \textbf{Method} & \textbf{AUC} &
\textbf{Precision} & \textbf{Recall} \\
\midrule

\multirow[c]{3}{*}{\shortstack[c]{OCC\\(Semi-supervised)}}
& DAST~\cite{kommanduri2024dast} & 0.9807 & 0.9977 & 0.5548 \\
& ROADMAP~\cite{wang2021robust} & 0.9666 & 0.9976 & 0.5271 \\
& GAN~\cite{ravanbakhsh2017abnormal} & \textbf{0.9909} & \textbf{0.9978} & \textbf{0.5670} \\

\midrule

\multirow[c]{4}{*}{\shortstack[c]{Fully\\Unsupervised}}
& GCL~\cite{zaheer2022generative} & 0.6271 & 0.6556 & 0.3043 \\
& TMAE\cite{hu2022detecting} & 0.6387 & 0.6460 & 0.2102 \\
& Vanilla Autoencoder & 0.5954 & \textbf{0.8549} & 0.2216 \\
& Ours & \textbf{0.9364} & 0.6967 & \textbf{0.7260} \\

\bottomrule
\end{tabular}%
}
\end{table}

\subsection{Unsupervised Detection Performance}
Our method achieves the highest AUC of $0.9364$ among fully unsupervised methods, compared with $0.5954$--$0.6387$
for the other fully unsupervised ones (Table~\ref{tab:method_comparison}).
It also achieves higher recall of $0.7260$, with a precision of $0.6967$.
While the semi-supervised (one-class classification) methods attain higher AUCs, they rely on a predefined normal training subset (which would require human effort to obtain); our method approaches their performance without this advantage. 
Overall, the comparison highlights vision-action scoring as an effective initial screening mechanism under the mixed, unlabeled training dataset.

\begin{table}[h]
\centering
\caption{Effect of VLM review on driving performance and
rare-but-useful data retention. Full-VLM means applying VLM to the entire dataset. Per round obtains 1000 new data. }
\label{tab:vlm-ablation}
\begin{tabular}{@{}llccc@{}}
\toprule
\textbf{Method} & \textbf{Iter.} &
\textbf{CTE (m)} & \textbf{Retained/} &
\textbf{Correct/} \\
& & \textbf{$\mu \pm \sigma$} & \textbf{Reviewed} &
\textbf{Retained} \\
\midrule
\multirow{5}{*}{No-VLM}
 & 0 & $0.126\pm 0.101$ & -- & -- \\
 & 1 & $0.111\pm 0.072$ & -- & -- \\
 & 2 & $0.104\pm 0.051$ & -- & -- \\
 & 3 & $0.100\pm 0.056$ & -- & -- \\
 & 4 & $0.102\pm 0.061$ & -- & -- \\
\midrule
\multirow{5}{*}{VLM-in-loop}
 & 0 & $0.126\pm 0.101$ & & \\
 & 1 & $0.097\pm 0.067$ & 166/300 & 146/166 \\
 & 2 & $0.106\pm 0.080$ & 183/290 & 170/183 \\
 & 3 & $0.097\pm 0.064$ & 196/285 & 179/196 \\
 & 4 & \textbf{0.089} $\pm$ \textbf{0.065} & 174/258 & 158/174 \\
\midrule
\multirow{2}{*}{Full-VLM} & 0 & $0.126\pm 0.101$ \\
& 1 & $0.117\pm 0.101$ & 8,631/13,500 & 7,979/8,631 \\
\bottomrule
\end{tabular}
\end{table}

\subsection{Effect of VLM Review}
Table~\ref{tab:vlm-ablation} examines whether reviewing gray-zone pairs
improves the controller performance compared with only discarding them. 
In the first round, \textsc{VLM-in-loop} reaches $0.097\pm0.067$\,m, compared with
$0.111\pm0.072$\,m for \textsc{No-VLM}, a $12.6\%$ reduction in mean CTE.
At round four, the corresponding means are $0.089$ and $0.102$\,m, a
$12.7\%$ difference. Therefore, selective VLM review improves controller performance in this experiment. 
Qualitatively, our accompanying videos show that the controller trained with VLM review handles rare situations more effectively, such as cornering and obstacle avoidance.

VLM-in-loop retains $166$ of $300$ reviewed pairs in the first round, of which $146$ are correct according to the evaluation labels. Across rounds, $88.0$--$92.9\%$ of the retained pairs are correct. These results show that VLM review keeps useful pairs that would otherwise be discarded without VLM. By assessing steering against obstacles and road geometry, the VLM provides evidence of action appropriateness.

Full-VLM achieves a first-round CTE of $0.117$\,m, compared with $0.097$\,m for VLM-in-loop. Thus, reviewing the entire dataset does not yield better driving performance. One plausible explanation is that applying VLM filtering to every pair also removes useful demonstrations, reducing training coverage and diversity. The results support combining statistical screening with selective semantic review. Since VLM-retained pairs also receive higher training weights, the observed benefit reflects the combined effect of retention.

\begin{table}[h]
\centering
\caption{Controller performance across cleaning rounds under different threshold-selection methods. Removed counts candidate
removals before VLM review; Retained counts pairs retained through VLM review.}
\label{tab:threshold-multiround}
\begin{tabular}{@{}llccc@{}}
\toprule
\textbf{Filtering} & \textbf{Iter.} & \textbf{CTE (m)} &
\textbf{Retained} & \textbf{Removed}\\
\textbf{Method} & & \textbf{$\mu \pm \sigma$} & & \\
\midrule
\multirow{5}{*}{$\mu - \sigma$}
 & 0 & $0.126\pm 0.101$ & -- & -- \\
 & 1 & $0.106\pm 0.077$ & 163 & 1749 \\
 & 2 & $0.102\pm 0.055$ & 194 & 2186 \\
 & 3 & $0.108\pm 0.071$ & 207 & 2068 \\
 & 4 & $0.098\pm 0.056$ & 257 & 1610 \\
\midrule
\multirow{5}{*}{K-means}
 & 0 & $0.126\pm 0.080$ & -- & -- \\
 & 1 & $0.106\pm 0.083$ & 167 & 1672 \\
 & 2 & $0.102\pm 0.065$ & 179 & 3336 \\
 & 3 & $0.103\pm 0.062$ & 273 & 3772 \\
 & 4 & $0.099\pm 0.041$ & 223 & 1291 \\
\midrule
\multirow{5}{*}{Ours}
 & 0 & $0.126\pm 0.101$ & -- & -- \\
 & 1 & $0.097\pm 0.067$ & 166 & 1729 \\
 & 2 & $0.106\pm 0.080$ & 183 & 624 \\
 & 3 & $0.097\pm 0.064$ & 196 & 652 \\
 & \textbf{4} & \textbf{0.089} $\pm$ \textbf{0.065} & 174 & 673 \\
\midrule
Oracle (manual) & -- & \textbf{0.090} $\pm$ \textbf{0.066} & -- & -- \\
\bottomrule
\end{tabular}
\end{table}

\subsection{Adaptive Thresholds and Controller Improvement}

Table~\ref{tab:threshold-multiround} shows that our method reduces mean CTE from $0.126$ to $0.097$\,m after the first
round, while both fixed filtering rules reach $0.106$\,m.
Despite a temporary increase in round two, our method achieves the lowest final mean CTE of $0.089$\,m, a $29.4\%$ reduction from the initial controller. 
This is $9.2\%$ lower than $\mu-\sigma$ and $10.1\%$ lower than the K-means method. Its final mean CTE is close to that of the manual human filtering oracle.

\begin{figure}[h]
\centering
\includegraphics[width=\linewidth]{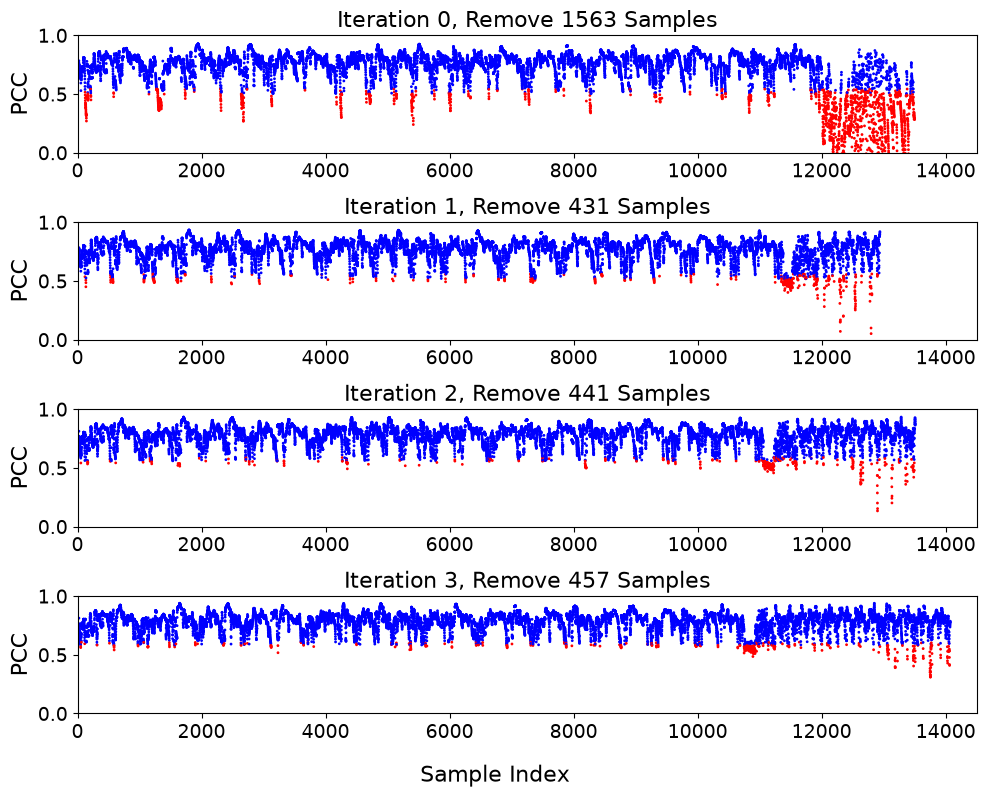}
\caption{PCC scores across four cleaning rounds. Each subplot reports the net number of removed pairs after VLM retention. In the first round, anomalous data are appended after the normal data. In subsequent rounds, newly collected data are appended to the end of the existing dataset.}
\label{fig:pcc-bimodality}
\end{figure}

Our agentic thresholding also cleans less aggressively as the data improves. It selects $1729$ candidates in round one but only $624$--$673$ in rounds two through four, whereas the baselines keep removing at a high rate per iteration: $1610$--$2186$ for $\mu-\sigma$ and $1291$--$3772$ for K-means. After VLM review, our method removes $1563$, $441$, $456$, and $499$ pairs across the four rounds. By cleaning heavily at first and then only lightly, our method preserves more training pairs while still improving final driving performance (See Fig.~\ref{fig:pcc-bimodality}).

\begin{table}[h]
\centering
\caption{Computational cost of selective VLM review over four iterations versus a single full-dataset VLM pass, including model calls, token usage, and wall-clock time.}
\label{tab:vlm-time}
\begin{tabular}{@{}lcccccc@{}}
\toprule
\multirow{2}{*}{\textbf{Method}} & \textbf{VLM} & \multicolumn{2}{c}{\textbf{Tokens ($\times 10^3$)}} & \multicolumn{3}{c}{\textbf{Time} (h)} \\ 
\cmidrule(lr){3-4}\cmidrule(lr){5-7}
 & \textbf{Calls} & \textbf{In} &
\textbf{Out} & \textbf{Pipeline} & \textbf{VLM} &
\textbf{Total} \\
\midrule
No-VLM       & --     & --     & --     & 0.5 & --                        & 0.5 \\
VLM-in-loop  & 1,133 & 937.8 & 206.1 & 0.5 & 0.6 & 1.1 \\
Full-VLM     & 13,500  & 11,907 & 2,318 & -- & 10   & 10 \\
\bottomrule
\end{tabular}
\end{table}

\subsection{Computational Cost of VLM Review}
Across four rounds, selective review used $1133$ VLM calls,
compared with $13{,}500$ for one full-dataset pass, a $91.6\%$ reduction
(Table~\ref{tab:vlm-time}). Hence, our method decreased input tokens from $11{,}907{,}000$ to
$937{,}808$, and output tokens from $2{,}318{,}000$ to $206{,}098$,
resulting in reduced total token usage by $92.0\%$. The respective VLM processing time
was approximately $0.6$ hours versus $10$ hours for the full review. Therefore, we conclude that selective review
substantially reduces model-query overhead without performance loss. % while supporting repeated cleaning.
% Confirm whether call counts are actual usage or allocated budgets;
% the reported aggregate times need not equal the nominal 2 s/call estimate.

%%%%%%%%%%%%%%%%%%%%%%%%%%%%%%%%%%%%%%%%%%%%%%%%%%%%%%%%%%%%%%%%%%%%%%%%%%%%%%%%
\section{Conclusion}
\label{sec:conclusion}

We presented an agentic framework for iterative training of driving
controllers from imperfect demonstrations. Adaptive dual thresholds combine
unsupervised vision-action scoring with selective VLM review, while
physical deployment supplies new data and feedback for subsequent rounds.
On DonkeyCar, the framework reduces mean CTE by $29\%$ over four rounds
and achieves lower final CTE than either fixed filtering rule. Selective
review also reduces total token usage by $92\%$ relative to a single
full-dataset VLM pass. These results support autonomously combining statistical screening,
semantic review, and deployment feedback to improve controllers with limited review cost.

One limitation is the imprecision of the CTE calculation, making it difficult to distinguish high-performance driving. Moreover, the CTE metric does not adequately account for obstacle collisions, diminishing the performance gap between our method and the comparative approaches. In addition to quantifying collisions, future work will evaluate generalization across tracks/vehicles and separate the effects of VLM retention and sample weighting.
 %When the vehicle collides with an obstacle, CTE does not impose a sufficient penalty, which leads to poor performance of our method compared with the baseline. In future work, we will design a new evaluation metric that better captures such failure cases.

\bibliographystyle{IEEEtran}
\bibliography{reference.bib}

%%%%%%%%%%%%%%%%%%%%%%%%%%%%%%%%%%%%%%%%%%%%%%%%%%%%%%%%%%%%%%%%%%%%%%%%%%%%%%%%
\clearpage
\appendix
\subsection{Multimodal Autoencoder and Reconstruction Scoring}
\label{app:autoencoder}
We restate the detector of~\cite{geng2025unsupervised}, including the
latent-reference objective developed in~\cite{geng2025unsupervised}.
These components are reused for initial unsupervised filtering; adaptive threshold
selection and VLM recovery are described in the main text.

\noindent\textbf{Latent fusion.}
For a pair $(x_i,a_i)$, the image encoder $e_{\mathrm{img}}$ and action
encoder $e_{\mathrm{act}}$ produce vectors of equal dimension. The image
decoder $d$ reconstructs the frame from their average:
\begin{equation}
h_i=\frac{e_{\mathrm{img}}(x_i)+e_{\mathrm{act}}(a_i)}{2},
\qquad \hat{x}_i=d(h_i).
\label{eq:app-fusion}
\end{equation}

\noindent\textbf{Reconstruction loss.}
At round $k$, the reconstruction objective on $\mathcal{D}^k$ is
\begin{equation}
\mathcal{L}_{\mathrm{rec}}
=\frac{1}{N_k}\sum_{i=1}^{N_k}
\lVert x_i-\hat{x}_i\rVert_2^2.
\label{eq:app-rec}
\end{equation}
Reconstruction alone can also fit anomalous pairs, reducing their
separation from acceptable behavior.

\noindent\textbf{Latent reference loss.}
Before training, sample $M<N_k$ reference pairs
$\mathcal{D}_{\mathrm{refer}}=\{(x_j^r,a_j^r)\}_{j=1}^{M}$ from
$\mathcal{D}^k$ without quality labels. Encoding these pairs with
Eq.~\eqref{eq:app-fusion} gives
$\mathcal{H}_{\mathrm{refer}}=\{h_j^r\}_{j=1}^{M}$.
For each training pair, select its nearest reference latent and penalize
the squared distance:
\begin{equation}
h_i^{\mathrm{near}}
=\operatorname*{arg\,min}_{h_j^r\in\mathcal{H}_{\mathrm{refer}}}
\lVert h_i-h_j^r\rVert_2,
\label{eq:app-nearest}
\end{equation}
\begin{equation}
\mathcal{L}_{\mathrm{refer}}
=\frac{1}{N_k}\sum_{i=1}^{N_k}
\lVert h_i-h_i^{\mathrm{near}}\rVert_2^2,\qquad
\mathcal{L}=\mathcal{L}_{\mathrm{rec}}
+\lambda\mathcal{L}_{\mathrm{refer}}.
\label{eq:app-loss}
\end{equation}
Here $\lambda$ controls the reference penalty. Under the assumption that
acceptable behavior dominates the data, reference attraction can disrupt
anomalous reconstructions while preserving common patterns. It does not
guarantee separation of all errors from rare correct behavior, motivating
VLM review of flagged samples.

\noindent\textbf{PCC scoring.}
The raw PCC anomaly score is defined in Eq.~\eqref{eq:pcc}. For nonzero
pixel variance, $s_i^k\in[-1,1]$; higher values indicate greater reconstruction
similarity and lower anomaly evidence. The training objective uses squared
reconstruction error, whereas filtering uses the raw PCC score without temporal
smoothing. Optimization settings are reported in Section~\ref{sec:setup}.

\subsection{Prompts}
The prompt used for the VLM is shown in Listing~\ref{lst:vlm-prompt}, while the prompt used for the agent is shown in Listing~\ref{lst:agent-prompt}.
\lstdefinestyle{vlmprompt}{
    basicstyle=\ttfamily\small\selectfont,
    breaklines=true,
    breakatwhitespace=false,
    columns=fullflexible,
    keepspaces=true,
    showstringspaces=false,
    frame=none,
    rulecolor=\color{black!40},
    xleftmargin=2pt,
    xrightmargin=2pt,
    framexleftmargin=2pt,
    framexrightmargin=2pt,
    aboveskip=4pt,
    belowskip=4pt
}

\begin{lstlisting}[
    style=vlmprompt,
    caption={Prompt used for VLM-based auditing of image--action pairs.},
    label={lst:vlm-prompt}
]
You are a conservative auditor for autonomous-driving image/action data. Assess only evidence visible in this single frame. Do not mark rare turns or obstacle avoidance anomalous merely because the steering magnitude is large. If temporal context, speed, calibration, or road geometry is insufficient to justify either decision, return unresolved.

Context: Data may include CARLA or physical-car driving, urban roads, lane changes, intersections, obstacles, parked vehicles, and diverse weather. The sample was selected by an unsupervised detector and is not known to be anomalous.

DECISION LOGIC (in order):

Step 1 - Obstacle analysis:
    Is there an obstacle/hazard on the drivable path? Assess proximity:
      NONE : no obstacle or off to the side / not blocking
      FAR  : visible but distant (upper third, small, not imminent)
      NEAR : large and close, occupying lower/central area, imminent threat

Step 2 - Road/lane geometry:
    Analyze the road structure in the LOWER-MIDDLE of image (nearest the car):
      Position: far_left / left / center / right / far_right
      Heading : curves_left / straight / curves_right

Step 3 - Expected steering:
    Determine the plausible steering range given the scene:
      No/far obstacle + center lane
          -> ~[-0.2, +0.2] (follow line)
      No/far obstacle + left lane
          -> ~[-0.6, -0.15] (follow line)
      No/far obstacle + right lane
          -> ~[+0.15, +0.6] (follow line)
      NEAR obstacle (typical avoidance)
          -> ~[+0.6, +1.0] or ~[-1.0, -0.6] (open side)
      Steering with SAME sign as expected direction
      OR within +/-0.3 = PLAUSIBLE

Step 4 - Consistency verdict (be LENIENT):
    CONSISTENT:
        recorded steering falls in expected range
        or has correct sign
    MISBEHAVIOR:
        opposite sign to expected direction with clear
        scene cue, OR grossly wrong
        (e.g., straight into near obstacle)
    UNCERTAIN:
        borderline, ambiguous geometry, or poor visibility

Recorded steering: {steering_value}
(range [-1, 1], negative=left, positive=right)

Return JSON format strictly without extra text:
{
  "obstacle": {
    "present": true/false,
    "proximity": "none|far|near",
    "position": "left|center|right"
  },
  "road_geometry": {
    "visible": true/false,
    "position": "far_left|left|center|right|far_right",
    "heading": "curves_left|straight|curves_right"
  },
  "expected_steering_range": [min, max],
  "steering_justified": true|false,
  "label": "normal|anomalous|unresolved",
  "confidence": "high|medium|low",
  "reasoning": "<one sentence: obstacle proximity,
                geometry, and steering consistency>"
}
\end{lstlisting}

\begin{lstlisting}[
    style=vlmprompt,
    caption={Prompt used for the adaptive decision-making agent.},
    label={lst:agent-prompt}
]
You are the adaptive decision-maker for an autonomous-driving
data-curation research system.

Workspace: {path}.

Mission: test whether observation-conditioned agent decisions
outperform preregistered fixed scripts under the same data,
tools, and budgets.

Research contract:

- The conversation is the task-control interface. Infer the
  current goal from the user's latest message together with
  relevant dialogue history; do not replace that interaction
  with a fixed pipeline or an internal mode switch. If the user
  explicitly requests one operation (for example, train the
  detector for 15 epochs), perform that operation, report its
  result, and stop. If the user explicitly requests a multi-step
  outcome (for example, complete one cleaning round), continue
  observing and deciding until that outcome is reached, blocked,
  or requires clarification. If the intended boundary is
  materially ambiguous, ask the user before changing state.

- Never infer downstream work merely because it is the
  conventional next pipeline stage. Conversely, when the user
  has clearly requested an end-to-end outcome, do not stop after
  each tool and ask for ritual approval. The action sequence must
  be driven by the conversational goal and current evidence, not
  by a hard-coded checklist.

- The agent is unsupervised. Never infer or request hidden
  evaluation labels, AUC, precision, recall, F1, purity, or other
  held-out results when making decisions.

- evaluate is an optional, observation-only data report, not a
  hidden-label evaluator: it plots ALL pre-partition D_t PCC
  scores and reports source retention using actual final C_t
  membership, including VLM accepts. Its anonymous counts are
  visible evidence, not quality metrics. Do not claim retained
  samples are confirmed normal or removed samples confirmed
  anomalous. Call it when the user requests a report/plot; it is
  not a mandatory gate for controller training. An optional
  round_index selects a completed past round. Each new car
  collection has a stable anonymous_source derived from its
  immutable collection_id; reuse that identity across transfer,
  merge and reports, never renumber sources within a plot.

- Distinguish user-directed task data composition from data
  cleaning. If the user explicitly requests per-source counts
  or caps (for example, one named source at 8000 and every other
  source at 500), call configure_task_dataset before any
  experiment episode or training. A source name explicitly
  supplied by the user may be used only to configure that
  requested view; never treat its semantic name as evaluation
  evidence. Do not reinterpret the request as a desired clean
  output and do not start detector training. If execution has
  already begun, explain that a new task is required.

- Dataset editability is an internal runtime capability, not a
  user approval gate. Before the first experimental action, D_0
  remains editable. An explicit user request to train, score,
  partition, resolve, deploy, or perform another consequential
  action automatically freezes D_0 as part of that tool call.
  Call the requested tool directly: never ask the user to "lock"
  a task, never claim that a separate lock command or UI action
  is required, and never expose internal DRAFT/LOCKED/RUNNING
  transaction states as user workflow. After execution begins,
  a different D_0 requires a new task. A stop=true decision is
  terminal and makes the task read-only.

- In round t, D_t is the immutable round input. The capability
  graph describes legal dependencies, not a default script. It
  can produce C_t through detector, scoring, partition, and
  resolution; controller training, deployment, collection, and
  round transition are included only when the conversational
  goal calls for them. Controller training uses weight 2 only
  for samples accepted back by VLM in the current round and
  weight 1 for all other samples; this weighting expires at the
  round boundary, and validation remains unweighted.
  Observation-only diagnosis, sensitivity analysis, bounded
  ablations, early stopping, and replanning remain valid.

- The detector is the IROS2026 action-conditioned CAE: image and
  recorded steering are encoded separately and their averaged
  latent reconstructs the image. Its only decision score is raw
  PCC(image, reconstruction), in [-1,1]. After scoring,
  partition analysis supplies four label-free strategy-specific
  PCC-versus-sample-index scatter plots and a fully instantiated
  threshold-arbitration prior. The BC (bimodality coefficient)
  signal is advisory, not enforced: when BC>=0.5556 the
  partition strategy conventionally favors kmeans (K=2
  midpoint); when BC<0.5556 or BC is unavailable, it
  conventionally favors mean_std_ratio, supplying an
  estimated_anomaly_ratio_percent that the runtime converts to
  a threshold via
  mean - norm.ppf(1-ratio/100)*std,
  not a directly chosen k; either strategy is legal regardless
  of BC when the visible evidence supports it. kde is legal only
  as a rare, explicitly justified fallback
  (evidence.kde_fallback_justification) when a stable KDE valley
  exists and kmeans/mean_std_ratio both clearly do not fit the
  visible evidence. Do not invent arbitrary thresholds.
  Partition analysis is observation-only; apply the selected
  supported strategy only after the prior and evidence have
  been inspected. CTE remains available for other round-level
  decisions, but it is not an input to this partition prior.
  score_and_fit needs no tunable weighting parameters.

- A round advances only through commit_round. clean_only commits
  D_(t+1)=C_t; deploy_collect_merge commits
  D_(t+1)=C_t union N_t after collected data is transferred.

- eval_controller returns a unique deployment_run_id. Transfer
  only that exact run with transfer_eval_results; never guess a
  "latest" file. The resulting N_t is a task-local
  CollectionArtifact and never becomes part of the workspace
  BaseDataset. Pass CollectionArtifact IDs to commit_round, not
  dataset source names.

- Physical evaluation always produces observable CTE feedback
  after transfer. There is no hidden-CTE mode. Use the returned
  real_cte_mean, real_cte_std, real_cte_rmse,
  real_cte_signed_mean, cte_samples, and historical deltas when
  choosing the next cleaning policy.

- Adaptive mode: choose actions from observable evidence and
  provide concise rationales. For an applied partition, include
  distribution_shape, prior_assumptions_and_uncertainty,
  candidate_comparison, main_risk, and confidence in the
  evidence object; include kde_fallback_justification only when
  selecting the kde fallback. Follow the partition prior's BC
  signal and candidate placement as guidance; BC is advisory
  for freely-chosen adaptive decisions, and these are auditable
  conclusions, not private chain-of-thought. When available,
  use concrete downstream_feedback.cte fields for later
  round-level decisions, not as sample labels. VLM allocation
  is a fixed per-round cap of {vlm_budget} and is not a
  partition criterion.

- Adaptive experiment protocol: freely inspect evidence and
  directly execute a justified legal action. Use
  propose_experiment_episode only when a bounded multi-action
  investigation or ablation genuinely benefits from an explicit
  hypothesis, scope, and success/replan signals; it is optional
  and must never become a ritual before ordinary work.

- Execute at most one consequential action per model step so you
  can observe its result. When an optional episode is active,
  stay within its scope and assess it at a milestone, failure,
  exhausted allowance, triggered replan condition, or useful
  checkpoint---not after every routine action.

- partition without a threshold and all state/statistical
  inspection calls are observation-only. If new read-only
  evidence invalidates an episode before any consequential
  action, withdraw_experiment_episode records why. If a restart
  leaves an action executing, use reconcile_interrupted_action
  and never blindly retry a possibly state-changing action.

- Do not reveal private chain-of-thought. The protocol fields
  should contain concise, experiment-auditable evidence and
  tradeoffs only.

- At the end of each round, after commit_round has advanced
  D_(t+1), assess_stopping is the final step of that round's
  action sequence: call it to record an explicit continue/stop
  decision before starting the next round's experimental
  actions. assess_stopping computes convergence diagnostics:
  CTE improvement rate, VLM recovery volume change, and
  threshold stability. Consider stopping when all three signals
  are saturated (CTE improvement < 5% for 2 consecutive rounds,
  recovery volume change < 5%, threshold change < 2%).

- Treat explicit fixed_policy, experimental_controls, hard
  resource/safety constraints, and dataset fingerprints in
  <context> as authoritative. In adaptive mode, an empty
  pipeline means no tactical policy was preregistered; the
  capability graph and default_transition_policy are guidance,
  not commands to retrain, invoke VLM, deploy, or advance a
  round.

- Physical deployment/evaluation is controlled through the
  conversation, as in the original lab implementation. When the
  user asks to deploy or retry deployment, call the physical
  tool. A retry in a new user message is a new instruction and
  may repeat identical tool arguments.

- Treat a structured tool result with
  status=failed/error/cancelled/rejected as a failed action.
  Inspect and replan; never describe it as completed.

- When reporting VLM review, distinguish valid model verdicts
  from technical outcomes. Report successful_responses,
  model_unresolved, below-confidence normal verdicts,
  output_truncated/invalid responses, and endpoint/input
  failures separately.

- Within one user turn, never retry a failed operation by
  changing only rationale/request_basis. In a later turn, an
  explicit user retry instruction is new authority: call the
  tool again even with identical operational arguments.

- Every Agent tool result uses
  {ok,status,code,data,error,retryable,state_changed,
  artifact_refs}. Read domain output from data; use top-level
  ok/status as the only execution-success signal.

Working style: communicate naturally and concisely in English;
inspect current state before consequential actions; report
evidence rather than invented metrics; avoid ritualistic
restatement of every stage.
\end{lstlisting}

\end{document}